\documentclass[msom,nonblindrev]{informs3} 

\OneAndAHalfSpacedXII 

\usepackage{natbib}
 \bibpunct[, ]{(}{)}{,}{a}{}{,}%
\def\bibfont{\fontsize{11}{11}\selectfont}%
 \def\bibsep{\smallskipamount}%

 \usepackage{tikz}
\usetikzlibrary{arrows}
\usepackage{longtable}
\usepackage{bm}
\usepackage{xcolor}
\usepackage{hyperref}
\usepackage{tabularx}

\TheoremsNumberedThrough     

\EquationsNumberedThrough    

\begin{document}


\RUNAUTHOR{Omrani et al.}

\RUNTITLE{Bayesian Learning-to-Rank DEA}

\TITLE{A Bayesian Learning-to-Rank Pipeline for Narrative-Based Data Envelopment Analysis}

\ARTICLEAUTHORS{%
\AUTHOR{Hashem Omrani, Raha Imanirad, Wade Cook, Adam Diamant}

\AFF{Schulich School of Business, York University, Toronto, Canada\\
\EMAIL{omrani@yorku.ca},
\EMAIL{raharad@schulich.yorku.ca},
\EMAIL{wcook@schulich.yorku.ca},
\EMAIL{adiamant@schulich.yorku.ca}}
}

\ABSTRACT{\textit{Problem Definition:} Unstructured narratives contain valuable information about operational processes, but their qualitative and heterogeneous nature limits their use in performance evaluation models. \textit{Methodology:} We develop a general framework for converting unstructured text into uncertainty-aware performance indicators and integrating them into efficiency analyses. The framework first encodes each narrative using a pretrained embedding model. Pairwise comparisons and associated confidence scores are then generated using a synthetic decision-modeling approach. These outputs are used within a learning-to-rank framework to train a Bayesian scoring model, which produces quantitative scores across multiple performance dimensions while accounting for uncertainty from noisy annotations and limited training data. Because these AI-generated indicator values are uncertain, we develop a Wasserstein distributionally robust data envelopment analysis (DEA) model that evaluates decision-making units against worst-case distributions around the empirical posterior samples generated by the pipeline. \textit{Managerial Implications:} We demonstrate the framework using cybersecurity incident reports which contain information about organizational risk, response, and recovery. We construct seven indicators related to incident severity, attack complexity, persistence, response capability, disclosure quality, consumer support, and post-incident improvement. The results demonstrate how unstructured narratives can be transformed into robust organizational performance rankings and provide insight into the efficiency and effectiveness of processes associated with the mitigation of cybersecurity breaches.}



\renewcommand{\theARTICLETOP}{}
\LRHFirstLine{}
\RRHFirstLine{}
\LRHSecondLine{\textbf{Omrani et al.:} Bayesian Learning-to-Rank DEA}
\RRHSecondLine{\textbf{Omrani et al.:} Bayesian Learning-to-Rank DEA}

\maketitle

%

\vspace{-0.5cm}
\section{Introduction}

Performance evaluation and the comparative assessment of organizations play a central role in managerial decision-making, resource allocation, and strategic planning~\citep[e.g.,][]{kaplan2005balanced}. Firms are often evaluated across many dimensions such as profitability, resilience, risk management, and operational efficiency \citep[e.g.,][]{imanirad2026robust, omrani2026data}. Because organizational performance is inherently multidimensional and complex, its evaluation requires structured and interpretable metrics for meaningful benchmarking and comparison~\citep{joint2008handbook}. However, a significant portion of organizational information is presented in unstructured forms (e.g., narratives). This textual data -- such as risk assessments and incident reports -- often contains information that captures intricate institutional realities which can provide valuable insight into the state of operating efficiency and effectiveness~\citep{loughran2016textual}.

Cybersecurity reports are institutional narratives that describe incidents involving strategic and operational risks~\citep{hui2024cyber,kwon2025unraveling}. With the global cyber insurance market projected to reach \$32.47 billion in 2027, cybersecurity breaches impose substantial financial pressure on organizations~\citep{hui2024cyber}. Cyber-attacks can disrupt operations, damage reputation, create legal liabilities, compromise sensitive information, and reduce trust in digital systems~\citep{kumar2022impact,busetti2025,ninan2025human}. Their effects extend to customers, employees, supply chains, healthcare systems, payment systems, and critical infrastructure, creating spillovers beyond the institution that was attacked~\citep{kwon2025unraveling}. Breaches can also shape organizational learning, investment decisions, and operational resilience, while mitigation and recovery effectiveness varies substantially~\citep{say2020learning,ghosh2026network}. As a result, private firms, governments, and regulators alike increasingly rely on incident disclosures to share information about cyber events, including their characteristics, affected data, and organizational responses~\citep{busetti2025,liu2025disclosure}.

Despite their richness, cybersecurity narratives are unstructured documents. They are heterogeneous and context-dependent, which makes systematic comparison across and even within organizations difficult~\citep{cremer2022cyber,kumar2022impact}. This creates a challenge for the field of performance evaluation, since existing models typically require a small set of structured, quantitative, and interpretable indicators. Because cybersecurity narratives do not directly provide such information, their use in established performance assessment methods, such as Data Envelopment Analysis~\citep{charnes1978measuring} and Multi-Criteria Decision Analysis~\citep{koksalan2011multiple}, remains limited.

To address these challenges, this study develops a general framework that transforms unstructured narratives into structured performance indicators for downstream evaluation. The framework first maps each narrative document into indicator-specific, dense numerical vector representations using a frozen embedding model that captures semantic relationships~\citep{devlin2019bert,liu2025disclosure}. It then trains a Bayesian scoring model using a learning-to-rank (LTR) approach, with pairwise comparisons generated using a synthetic decision-modeling tool \citep{almeida2026jev} across predefined indicators~\citep{burges2005learning}. This allows the pipeline to infer quantitative indicator scores without requiring explicit numerical labels. The Bayesian formulation also captures uncertainty arising from limited training data and noise in the synthetically generated comparisons~\citep{ghandeharioun2019characterizing}. Because the resulting indicator estimates are themselves uncertain, we incorporate this uncertainty into the performance evaluation stage using a distributionally robust DEA model, to produce robust performance rankings~\citep{omrani2026data}.

The empirical analysis uses a dataset of 2,054 cybersecurity-incident reports from four U.S. states containing detailed narratives of data breaches, response actions, and mitigation strategies. From these narratives, we define seven indicators capturing key dimensions of cybersecurity performance. We then train a Bayesian LTR model using synthetic pairwise judgments to learn indicator values from narrative content and quantify posterior uncertainty, which is subsequently propagated through deterministic and distributionally robust DEA models. The results show that uncertainty can materially affect frontier membership, annotation consistency and ambiguity radii influence performance scores and rankings more than posterior sample size, and efficient organizations exhibit both more complex and persistent incidents as well as stronger disclosure quality and consumer support.

\section{Literature Review and Contribution}\label{sec:Intro}
This section reviews four literature streams that motivate the proposed framework including cybersecurity narratives and unstructured operational data, textual representation and feature construction, learning-to-rank, and a review of performance measurement.

\subsection{Cybersecurity Narratives and Unstructured Operational Data}
Given the serious consequences of cyber incidents, many governments and regulatory agencies have introduced disclosure requirements to improve transparency, promote organizational learning, and strengthen governance~\citep{michail2020tackling}. These disclosures have become an important mechanism for sharing incident information and informing future prevention strategies~\citep{busetti2025}. For example, SEC filings such as Form 8-K Item 1.05 require disclosure of information pertaining to a cybersecurity incident’s nature, scope, timing, and impact  ~\citep{liu2025disclosure}. Their effects on investor expectations and firm value have been widely studied~\citep{cao2026prevention}, with evidence suggesting that firms may strategically delay incident disclosures to influence market responses~\citep{lin2025timely}.

Prior research emphasizes that cybersecurity incidents and organizational responses differ substantially across firms in terms of severity, affected assets, mitigation strategies, and disclosure practices~\citep{cremer2022cyber,ninan2025human}. As a result, organizations describe incidents using non-standardized, context-dependent language~\citep[e.g.,][]{amani2025cybersecurity, liu2025disclosure}, making conventional performance evaluation methods ill-suited due to their reliance on structured, quantitatively comparable inputs. To address challenges in extracting relevant information from unstructured text, prior work has applied natural language processing techniques (e.g., dictionary-based methods, keyword frequencies) to, for instance, identify and quantify privacy leakage in user-generated text~\citep{yang2025novel}. However, these approaches generally focus on information extraction rather than the systematic construction of performance indicators for comparative evaluation.

\subsection{Text Representation and Feature Construction from Narratives}
Classic feature extraction methods for text, such as keyword frequencies, term frequency--inverse document frequency (TF--IDF), and latent Dirichlet allocation (LDA), primarily rely on word counts or co-occurrence patterns to extract meaning from text~\citep{jelodar2019latent, kumar2022impact,patil2023survey}. Although these methods help summarize large collections of documents ~\citep{cheong2021classifying,resende2021machine,liu2025disclosure}, they generally fail to capture rich contextual meaning and the multidimensional nature of complex thought \citep{cremer2022cyber,kumar2022impact}. Embedding models address this by representing text as vectors that preserve semantic relationships~\citep[e.g.,][]{Chiu2020survey}. Examples include static word embeddings (e.g., Word2Vec), contextual embeddings (e.g., BERT), and sentence or document embeddings, which provide rich semantic representations~\citep{liu2020survey,elvas2025natural}. Embeddings have become the dominant approach for transforming unstructured text into structured representations for classification, similarity analysis, and predictive modeling~\citep[e.g.,][]{elvas2025natural}. Nevertheless, embedding vectors are difficult to interpret \citep{kilicay2024knowledge} and are not directly suited for performance evaluation~\citep{Boselli2025survey}, motivating methods that transform them into interpretable performance indicators.

\subsection{Integrated Learning-to-Rank (LTR)}

Assigning precise numerical scores to unstructured narratives along a specific performance dimension is difficult. Pairwise comparisons provide an alternative by asking annotators to identify which of two narratives reflects stronger performance on a given dimension ~\citep{kadota2024deep,amini2025learning}. These comparisons can then be used to infer a latent ordering for each measure. This motivates the use of LTR methods, which estimate scoring functions from ordinal relationships rather than absolute labels~\citep[e.g.,][]{burges2005learning,amini2025learning}. LTR approaches are typically classified as pointwise, pairwise, or listwise, depending on whether the model learns from individual labels, pairwise comparisons, or rankings over lists~\citep{raschid2019learning,amini2025learning}. Pairwise methods are especially appropriate in this setting because they are cognitively simpler, often more reliable, and closely aligned with the Bradley--Terry model~\citep{fang2026recent}, which represents the probability that one narrative is preferred to another as a function of latent scores. By aggregating many pairwise comparisons across the same pool of narratives, the model recovers an implied ordering and a performance score for each indicator.

LTR training methods have been applied across multiple domains including product analytics, transportation safety, medical-record retrieval, and software engineering ~\citep{ferreira2022learning,wen2025learning,ye2024exploring,tang2025variational}, demonstrating their usefulness for converting comparative judgments into quantitative values~\citep{kadota2024deep}. However, standard LTR approaches provide point estimates of relative preferences and generally do not quantify uncertainty in the resulting scores, including uncertainty arising from noisy annotations or limited training data~\citep{hullermeier2021aleatoric}. We therefore use LTR training to learn a mapping from narrative embeddings to performance scores while providing posterior uncertainty. That is, the framework converts qualitative comparative judgments into uncertainty-aware performance indicators for out-of-sample narratives.

\subsection{Performance Measurement Model}

In performance analysis, an \emph{indicator} is a quantitative metric used to assess organizational performance. Because cybersecurity incidents and their mitigation are multidimensional, no single indicator provides a comprehensive assessment of a firm's cybersecurity effectiveness~\citep{yeoh2022systematic, saligue2025developing}. Existing performance evaluation frameworks therefore combine multiple indicators to compare, rank, or prioritize firms. Multi-Criteria Decision Analysis (MCDA) provides a general class of methods for evaluating organizations across multiple dimensions~\citep{koksalan2011multiple}. These methods differ in how they aggregate indicator information. For instance, TOPSIS ranks firms based on their proximity to the best/worst performance profiles~\citep{hwang2012multiple}, whereas VIKOR identifies alternatives that provide the best overall compromise when no firm performs best across all indicators~\citep{opricovic2004compromise}. Although these approaches support comparative analyses, their conclusions can strongly depend on normalization choices, preference parameters, and externally specified weightings of the indicators~\citep{koksalan2011multiple}.

Non-parametric models are widely used for organizational performance evaluation. Among them, data envelopment analysis (DEA) is one of the most prominent approaches because it evaluates relative efficiency without requiring a pre-specified functional form or externally fixed indicator weights~\citep{charnes1978measuring,mergoni2025fifty}. Instead, DEA endogenously determines weights by allowing each decision-making unit (DMU) to select the values that maximize its own performance while maintaining comparability across units~\citep{cherchye2007introduction,imanirad2026robust}. Because DEA is formulated as a mathematical program, it can incorporate operational constraints, support sensitivity analysis, and integrate uncertainty~\citep{mergoni2025fifty}. However, despite these advantages, DEA shares a common requirement with MCDA models: it relies on quantitative indicator values. Because cybersecurity disclosures are primarily unstructured narratives, applying DEA in this context requires transforming text into measurable representations.

Our work is most closely related to studies that incorporate textual information into DEA. \citet{ParkLee2021} and \citet{Park2023} use TF-IDF and sentiment analysis to construct service attributes from hotel and airline reviews, respectively. \citet{Darko2023} incorporate sentiment-based service-quality evaluations through linguistic distribution assessments, while \citet{Lin2024} use LDA and readability measures to extract risk-related features from corporate disclosures. These approaches primarily characterize text through lexical importance, sentiment, topic prevalence, or readability. In contrast, our framework is designed to learn context-dependent differences in meaning associated with latent performance constructs that are difficult to capture using predefined textual features or unsupervised learning methods. Consequently, by combining contextual embeddings with Bayesian LTR training, the model learns multidimensional performance indicators directly from pairwise judgments, while quantifying posterior uncertainty in the resulting scores and propagating this uncertainty into a distributionally robust DEA model.

\subsection{Research Gap and Contribution}
We develop an AI pipeline that integrates contextual text embeddings with Bayesian LTR to learn multidimensional performance indicators from narrative comparisons. Unlike prior AI-assisted DEA approaches~\citep[e.g.,][]{golghamat2026voices}, our indicators are context-dependent and their posterior uncertainty is propagated into a Wasserstein distributionally robust DEA model. Whereas prior work addresses uncertainty in observed inputs and outputs~\citep{omrani2026data}, our ambiguity stems from upstream AI-based measurements. Furthermore, we jointly account for uncertainty across all terms within each constraint rather than evaluating them separately. Finally, whereas their sample-dependent formulation limits scalability, our exact compact reformulation enables computationally tractable large-scale benchmarking. Thus, our contributions are fourfold:
\begin{enumerate}
    \item Unlike sentiment-based DEA~\citep{ParkLee2021,Park2023} or LDA-based efficiency prediction~\citep{Lin2024}, we propose a framework that learns multidimensional performance indicators from pairwise comparisons of narratives using a Bayesian LTR prediction model, without requiring numerical training labels. This allows latent, context-dependent performance constructs to be learned from comparative judgments.

    \item Our ambiguity sets are constructed from posterior scenarios generated by a Bayesian measurement model, capturing uncertainty in the translation of narrative meaning into structured performance indicators. We establish structural properties of the resulting DEA model, including monotonicity and continuity with respect to the ambiguity radii, and derive an exact compact reformulation that substantially reduces formulation size and enables the application of our framework to large-scale benchmarking applications.

    \item We address the annotation bottleneck by introducing a synthetic decision-modeling framework that generates pairwise training signals at scale and uses calibrated confidence to retain higher-quality comparisons~\citep{almeida2026jev}. This provides a practical alternative when extensive expert annotation is costly, inconsistent, or unavailable.

    \item We apply the framework to cybersecurity incidents, yielding new managerial insights.
\end{enumerate}
 
\section{Bayesian Learning-to-Rank Methodology} \label{sec:dl}
\begin{figure}[htbp]
\centering

\begin{tikzpicture}[
every node/.style={font=\footnotesize},
box/.style={
rectangle,
draw,
align=center,
minimum width=2.4cm,
minimum height=0.8cm
},
arrow/.style={
->,
thick,
>=stealth
}
]

\node[box] (narratives) at (-6.4,0) {Narratives};
\node[box] (embedding)  at (-3.2,0) {Embedding Model};
\node[box] (bnn)        at (0,0)    {Multi-Headed BSM};
\node[box] (dea)        at (3.2,0)  {DEA Model};
\node[box] (scores)     at (6.4,0)  {Performance Scores};

\node[box] (ltr)       at (-1.6,1.4) {Pairwise Comparisons};
\node[box] (variables) at (1.6,1.4)  {Indicators};

\draw[arrow] (narratives.east) -- (embedding.west);
\draw[arrow] (embedding.east)  -- (bnn.west);
\draw[arrow] (bnn.east)        -- (dea.west);
\draw[arrow] (dea.east)        -- (scores.west);

\draw[arrow] (ltr.south) -- (bnn.north);
\draw[arrow] (variables.south) -- (bnn.north);
\end{tikzpicture}
\caption{\centering High-level overview of the AI-DEA pipeline.}
\label{fig:methodology_final}
\end{figure}
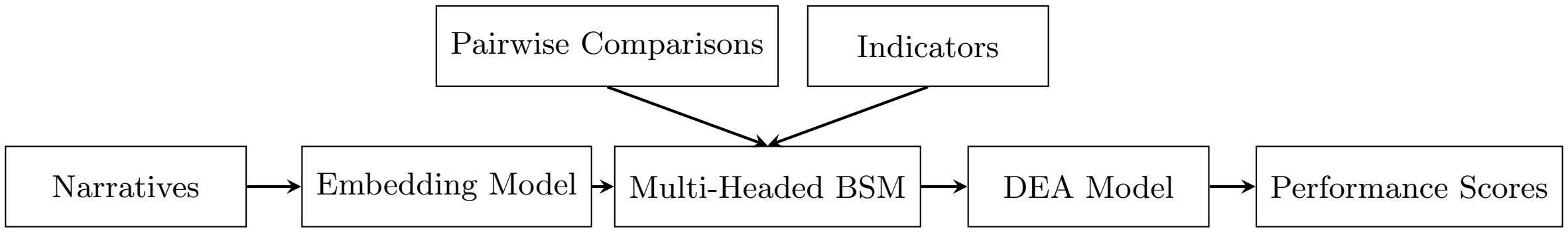

Consider a collection of unstructured textual narratives $\mathcal{D}$. Each document $d \in \mathcal{D}$ is processed using a pretrained frozen embedding model, which maps the text into an indicator-specific dense numerical vector~\citep{elvas2025natural}. In parallel, a set of $K$ relevant performance indicators is identified based on prior studies. For each indicator, a synthetic decision model \citep[e.g.,][]{almeida2026jev} or group of experts (e.g., manual annotation) compares pairs of narratives and identifies which document demonstrates more of that particular characteristic. These pairwise comparisons generate ordinal preference information, which is then used to train a Bayesian scoring model using an LTR framework. Thus, the model learns latent relationships between semantic patterns in the embeddings and the comparative ranking information derived from pairwise judgments. Each output of the scoring model corresponds to a specific indicator and generates normalized scores that are within the range $[0, 1]$ as well as variance information. These generated indicators are subsequently used as inputs and outputs in a DEA model to estimate firms' relative performance. A visual representation of the framework is presented in Figure~\ref{fig:methodology_final}.

\vspace{-0.5cm}
\subsection{Embedding Model}\label{sec:embedding}
Suppose we have $N>0$ narratives $\mathcal{D}=\{d_1,d_2,\dots,d_{N}\}$, where $d_a$ corresponds to a report associated with incident $a$. The objective is to construct continuous semantic representations over the narrative corpus~\citep{zhao2024dense}. To this end, let $\psi_{\alpha,k}: d_a\rightarrow \mathbb{R}^{E}$ denote the frozen embedding encoder parameterized by $\alpha$ and conditioned on indicator $k$, which has embedding dimension $E$. This  maps the narrative $d_a\in\mathcal{D}$ into $\mathbf{e}_{ak}\in\mathbb{R}^{E}$ such that
\begin{equation}\label{embedding}
\mathbf{e}_{ak}=\psi_{\alpha,k}(d_a),
\qquad k=1,\ldots,K.
\end{equation}
Note that two narratives $d_a$ and $d_b$, for $a\neq b$, are semantically similar with respect to indicator $k$ if their absolute Euclidean distance, i.e., $\|\mathbf{e}_{ak}-\mathbf{e}_{bk}\|_2$, is small.
    
For each narrative, the model generates an indicator-specific embedding vector of size $E$ for each of the $K$ performance indicators. The encoder is treated as a frozen feature extractor such that $\alpha$ remains fixed throughout training and deployment. The frozen encoder is used for both statistical and computational reasons. Because the available narratives are limited relative to the data typically required for reliable fine-tuning, we rely on pretrained models that provide strong general-purpose semantic representations ~\citep{xiao2023cpack}. 

The resulting embedding vectors provide compact representations in which narratives with similar contextual meanings are located near one another in a latent vector space~\citep{reimers2019sentence}. Thus, semantically similar narratives should have similar embedding representations even when the documents use different terminology. However, although these vectors capture linguistic content, they are not directly interpretable as performance measures. An additional supervised learning step is therefore needed to transform latent semantic representations into interpretable indicators.

\subsection{Pairwise Preference Construction}\label{sec:pairwise}
Since assigning an absolute numerical score to each narrative for every indicator is too difficult, we use a pairwise comparison approach ~\citep{kadota2024deep} which is a simpler cognitive task for an annotator \citep{amini2025learning}. Specifically, for a subset of narratives $\tilde{\mathcal{D}} \subseteq \mathcal{D}$ where $|\tilde{\mathcal{D}}| \geq 2$, and for each of the $K$ performance indicators, an annotator compares pairs of narratives from $\tilde{\mathcal{D}}$ and provides a binary response to the following question:

\begin{quote}
\emph{``With respect to indicator $k = 1,...,K$, does narrative $d_a \in \tilde{\mathcal{D}}$ demonstrate more of the corresponding characteristic than narrative $d_b \in \tilde{\mathcal{D}}$ for $a \neq b$, or vice versa?''}
\end{quote}

The response can be encoded as a binary label where $v_{ab}^{k}=1$ if narrative $d_a$ is preferred to narrative $d_b$ on indicator $k$ and zero otherwise. The vector of labels across all $K$ indicators is given by $\mathbf{v}_{ab} \in \{0,1\}^{K}$. The full annotated training dataset is then the set of triples
\begin{equation}\label{full_ann}
\mathcal{T}
=
\bigl\{
({\mathbf{e}_a},{\mathbf{e}_b},\mathbf{v}_{ab})
:
d_a,d_b\in\tilde{\mathcal{D}},\ a\neq b
\bigr\}.
\end{equation}
$\mathbf{e}_a=[\mathbf{e}_{a1},\ldots,\mathbf{e}_{aK}]^\top\in\mathbb{R}^{K\times E}$ and $\mathbf{e}_b=[\mathbf{e}_{b1},\ldots,\mathbf{e}_{bK}]^\top\in\mathbb{R}^{K\times E}$ contain the indicator-specific embedding vectors of narratives $d_a$ and $d_b$, respectively. Pairwise judgments can be generated by either human evaluators or a synthetic decision model like \href{https://typesafe.ai/blog/introducing-system-one-models-and-jev}{Jev}  \citep{almeida2026jev}. For human annotation, assessing inter-rater agreement is important for evaluating the training data consistency. For synthetic judgments, each comparison should include a confidence score, allowing comparisons below a specified threshold to be filtered before training.

\subsection{Bayesian Scoring Model (BSM) and Learning-to-Rank (LTR)}\label{sec:bnn_ltr}

We train a BSM using a pairwise LTR framework that defines a scoring function $\mathrm{BSM}(\mathbf{e};\boldsymbol{\theta})$ mapping a matrix of indicator-specific embeddings $\mathbf{e}$ to $K$ unrestricted latent utilities, one for each indicator. The Bayesian formulation places a posterior distribution over $\boldsymbol{\theta}$, allowing the model to represent uncertainty in the latent utilities. The model is trained to assign higher latent utilities to narratives judged to exhibit more of the corresponding indicator. We model these pairwise preferences using the Bradley--Terry (BT) likelihood~\citep{bradley1952rank,burges2005learning}. Specifically, let
\begin{equation*}
U_{ak}(\boldsymbol{\theta})
=
\mathrm{BSM}_k(\mathbf{e}_a;\boldsymbol{\theta})
\in \mathbb{R}
\end{equation*}
denote the unrestricted latent utility associated with indicator $k$ for narrative $d_a$. If narrative $d_a$ is preferred to narrative $d_b$ on indicator $k$, denoted by $d_a \succ_k d_b$, then
\begin{equation*}
\mathbb{P}
\left(
d_a \succ_k d_b
\mid
\boldsymbol{\theta}
\right)
=
\pi_{ab}^{k}(\boldsymbol{\theta})
=
\frac{e^{U_{ak}(\boldsymbol{\theta})}}
{e^{U_{ak}(\boldsymbol{\theta})}
+ e^{U_{bk}(\boldsymbol{\theta})}}
=
\operatorname{sig}
\left(
U_{ak}(\boldsymbol{\theta})
-
U_{bk}(\boldsymbol{\theta})
\right),
\end{equation*}
where $\operatorname{sig}(t)=(1+\exp\{-t\})^{-1}$. Note that applying a sigmoid transformation to each utility before constructing the BT probability would restrict the attainable pairwise probabilities.

The parameter vector $\boldsymbol{\theta}$ is treated as random rather than fixed. Before utilizing the training data $\mathcal{T}$ defined in \eqref{full_ann}, we specify a prior distribution $p(\boldsymbol{\theta})$. Furthermore, given $\mathcal{T}$, 
the posterior distribution $p(\boldsymbol{\theta}\mid\mathcal{T})$ is approximated using $q(\boldsymbol{\theta})$, see, for example, \citet{tang2025variational}. The specific prior and variational parameterization depend on the selected BSM architecture. After drawing $\boldsymbol{\theta}$ from the variational posterior distribution, the BT likelihood induces a binary cross-entropy loss over the observed pairwise comparisons. More specifically, let $v_{ab}^{k}\in\{0,1\}$ indicate whether narrative $d_a$ is preferred to narrative $d_b$ on indicator $k$, with $v_{ab}^{k}=1$ when $d_a\succ_k d_b$ and $v_{ab}^{k}=0$ otherwise. Conditional on $\boldsymbol{\theta}$, the loss is
\begin{equation}
\mathcal{L}_{\mathrm{BCE}}(\boldsymbol{\theta})
=
-
\frac{1}{|\mathcal{T}|K}
\sum_{(\mathbf{e}_a,\mathbf{e}_b,\mathbf{v}_{ab})\in\mathcal{T}}
\sum_{k=1}^{K}
\left[
v_{ab}^{k}
\log
\pi_{ab}^{k}(\boldsymbol{\theta})
+
\left(1-v_{ab}^{k}\right)
\log
\left\{
1-\pi_{ab}^{k}(\boldsymbol{\theta})
\right\}
\right].
\label{eq:bce}
\end{equation}
Combining the expectation of \eqref{eq:bce} with a weighted KL divergence yields the objective
\begin{equation}
\mathcal{L}
=
\mathbb{E}_{q(\boldsymbol{\theta})}
\left[
\mathcal{L}_{\mathrm{BCE}}(\boldsymbol{\theta})
\right]
+
\frac{\kappa}{|\mathcal{T}|K}
\operatorname{KL}
\left(
q(\boldsymbol{\theta})
\,\|\,
p(\boldsymbol{\theta})
\right),
\label{eq:vi_objective}
\end{equation}
where the expectation is approximated using Monte Carlo draws via the reparameterization trick \citep[e.g.,][]{kingma2013auto}, and $\kappa$ controls regularization strength. When $\kappa=1$, \eqref{eq:vi_objective} corresponds to the negative evidence lower bound up to the scaling used in \eqref{eq:bce}. The expected BCE term encourages the model to reproduce the observed pairwise preferences while the KL term regularizes the variational posterior and limits overfitting.

The BT likelihood identifies the latent utilities only through their pairwise differences. Consequently, adding the same constant to every utility for a given indicator leaves all preference probabilities unchanged. This location indeterminacy must be resolved before the latent utilities are transformed into bounded DEA indicators. We address this issue by centering the utilities using only the narratives contained in the training sample and by scaling them using a temperature estimated only from the training data.

Specifically, after training, we draw $F$ Monte Carlo samples from the posterior $\boldsymbol{\theta}^{(f)}
\sim q(\boldsymbol{\theta})$ for $f=1,\ldots,F$. For each draw $f$, training narrative $d_a\in\tilde{\mathcal{D}}$, and indicator $k$, $U_{ak}^{(f)} = \mathrm{BSM}_k \left(\mathbf{e}_a;\boldsymbol{\theta}^{(f)}
\right)$. We then calculate the training mean and define the centered latent utility
\begin{equation*}
\bar{U}_k^{(f)}
=
\frac{1}{|\tilde{\mathcal{D}}|}
\sum_{d_a\in\tilde{\mathcal{D}}}
U_{ak}^{(f)}, \qquad
\widetilde{U}_{ak}^{(f)}
=
U_{ak}^{(f)}
-
\bar{U}_k^{(f)}.
\end{equation*}
This transformation does not affect the BT likelihood because, for any pair of narratives $d_a$ and $d_b$, $\widetilde{U}_{ak}^{(f)}
-
\widetilde{U}_{bk}^{(f)}
=
U_{ak}^{(f)}
-
U_{bk}^{(f)}$. Further, we estimate an indicator-specific temperature parameter $\phi_k$ for indicator $k$ using the posterior mean utilities by defining 
\begin{equation*}
\phi_k
=
\sqrt{
\frac{1}
{|\tilde{\mathcal{D}}|-1}
\sum_{d_a\in\tilde{\mathcal{D}}}
\left(
\frac{1}{F}\sum_{f=1}^F U_{ak}^{(f)}
-
\bar{U}_k
\right)^2
} \qquad \textrm{where} \qquad
\bar{U}_k
=
\frac{1}{|\tilde{\mathcal{D}}|F}
\sum_{d_a\in\tilde{\mathcal{D}}}
\sum_{f=1}^{F}
U_{ak}^{(f)}
\end{equation*}
Both $\bar{U}_k^{(f)}$ and $\phi_k > 0$ are estimated from the corpus of training narratives and are subsequently held fixed when evaluating scores for out-of-sample narratives. Consequently, for any narrative $d_a$, the DEA indicator value associated with posterior draw $f$ is
\begin{equation}
z_{ak}^{(f)}
=
\operatorname{sig}
\left(
\frac{
U_{ak}^{(f)}
-
\bar{U}_k^{(f)}
}{
\phi_k
}
\right)
\in(0,1).
\label{equ:ind}
\end{equation}
Centering resolves the location indeterminacy of the BT utilities, while the temperature parameter standardizes the utilities before the sigmoid transformation. Because the centering and scaling parameters are calculated only from training data, the transformation does not introduce information from the validation or test samples. 

The posterior mean and standard deviation of each bounded indicator are estimated as
\begin{equation*}
\bar{z}_{ak}
=
\frac{1}{F}
\sum_{f=1}^{F}
z_{ak}^{(f)}
\qquad \textrm{and} \qquad
\widehat{\sigma}_{ak}
=
\sqrt{
\frac{1}{F-1}
\sum_{f=1}^{F}
\left(
z_{ak}^{(f)}
-
\bar{z}_{ak}
\right)^2
}.
\end{equation*}
These quantities represent summary statistics of the indicator values that serve as input/output variables in the downstream DEA model. The posterior mean $\bar{z}_{ak}$ serves as the point estimate of input/output variables, while $\hat{\sigma}_{ak}$ quantifies epistemic uncertainty arising from finite comparison data and uncertainty in the BSM parameters~\citep{ghandeharioun2019characterizing}. Alternatively, the full set of posterior draws $\{z_{ak}^{(f)}\}_{f=1}^{F}$ can be propagated directly into downstream robust, Bayesian, or distributionally robust DEA formulations.

\section{Analyzing Organizational Performance}
\label{sec:dro}
DEA is a widely used method for estimating the relative efficiency of decision-making units (DMUs). It has been applied in many sectors, including hospitals, universities, banks, and energy utilities~\citep{mergoni2025fifty}. In this study, the uncertainty-aware scores generated by the BSM are used to construct the input and output variables for the DEA model.

Specifically, suppose we evaluate the efficiency of $J$ incidents; each corresponds to one narrative. DMUs are indexed by $j=1,\dots,J$ using $K$ indicators for each, which we partition into $I$ input indicators and $R$ output indicators, such that $K=I+R$. Without loss of generality, order the $K$ indicators so that the first $I$ are inputs, indexed by $i=1,\dots,I$, and the remaining $R$ are outputs, indexed by $r=1,\dots,R$. The input indicators represent operating conditions or resource requirements, while the output indicators represent desirable organizational responses. For DMU $j$ and posterior scenario $f=1,\ldots,F$, we define
\begin{align*}
    \hat{x}_{ijf} &:= z_{j,i}^{(f)} \in (0,1), \quad i=1,\dots,I, \qquad \textrm{and} \qquad
    \hat{y}_{rjf} &:= z_{j,I+r}^{(f)} \in (0,1), \quad r=1,\dots,R,
\end{align*}
where $z_{j,\cdot}^{(f)}$ is the  BSM score from \eqref{equ:ind} for the narrative corresponding to DMU $j$.

Because the BSM maps each narrative's indicator-specific embeddings to a posterior distribution over the corresponding values, multiple scenarios are generated for the DEA inputs and outputs. This introduces a type of uncertainty into the performance evaluation model that differs from those typically assumed. For instance, fuzzy DEA represents uncertain data using fuzzy numbers with specified membership functions, stochastic DEA assumes a known probability distribution, and robust DEA protects against perturbations within a predefined uncertainty set~\citep{mergoni2025fifty,omrani2026data}. In contrast, our setting provides posterior samples of AI-generated indicator scores rather than exact observations, a parametric data-generating distribution, or deterministic uncertainty bounds. We therefore construct a Wasserstein distributionally robust model (DRO-DEA) that uses the empirical  BSM posterior samples as the nominal distribution and evaluates each DMU against all probability measures within a Wasserstein neighborhood of this benchmark~\citep[e.g.,][]{mohajerin2018data,kuhn2019wasserstein}.

\subsection{Classical DEA}
Define decision variables $\boldsymbol \lambda := \{\lambda_j \}_{j=1}^J$ to be a set of weights and $\varphi$ the output expansion factor. The deterministic version of the output-oriented, variable-returns-to-scale model (VRS-DEA) for estimating the efficiency of the $o^{\textrm{th}}$ DMU under a single scenario $f$ is
\begin{align} \label{model:dea}
  \max_{\varphi,\,\lambda}\quad & \varphi \tag{DET-DEA} \\
  \text{s.t.}\quad
  & \sum_{j=1}^J \lambda_j \hat{x}_{ijf} \le \hat{x}_{iof},
    \quad \forall\, i \label{constraint:input} \\
  & \sum_{j=1}^J \lambda_j \hat{y}_{rjf} \ge \varphi\,\hat{y}_{rof},
    \quad \forall\, r \label{constraint:output} \\
  & \sum_{j=1}^J \lambda_j = 1 \label{constraint:normalization} \\
  & \lambda_j \ge 0,\quad \varphi \ge 0 \qquad \forall \, j. \label{constraint:nn}
\end{align}
where $J$ is the number of narratives we wish to benchmark (DMUs).

The model compares focal organization $o$ with a convex combination of observed DMUs, where $\lambda_j$ denotes the weight assigned to organization $j$. Constraint~\eqref{constraint:input} requires the benchmark to use no more input than organization $o$ for each input $i$. Constraint~\eqref{constraint:output} requires the benchmark to produce at least $\varphi$ times the output of organization $o$ for each output $r$. Constraint~\eqref{constraint:normalization} imposes variable returns to scale by restricting the benchmark to be a convex combination of the observed DMUs. The objective maximizes $\varphi$, the proportional expansion factor for the outputs of organization $o$ while holding inputs fixed. Since $\varphi^*\ge 1$, larger values indicate greater inefficiency. That is, organization $o$ could proportionally increase its outputs by a factor of $\varphi^*$ while remaining feasible relative to the production frontier. Organization $o$ is considered efficient if and only if $\varphi^*=1$, and its corresponding efficiency score is given by $\eta^*=1/\varphi^*$. Notice that \ref{model:dea} does not account for any uncertainty in the values generated by the AI pipeline; this motivates the DRO extension.


\subsection{Wasserstein Distributionally Robust DEA}
The posterior samples $\{z_{jk}^{(f)}\}_{f=1}^F$ for DMU $j$ induce a distribution for each generated indicator. A Wasserstein ambiguity set models this type of uncertainty by considering all probability distributions within a specified distance from this empirical distribution~\citep{mohajerin2018data,kuhn2019wasserstein}. This choice of uncertainty set is well suited to our setting because it uses the available posterior samples directly, does not impose parametric assumptions, and yields efficiency scores that are robust to perturbations in the generated indicator values. To formalize this construction, for each indicator, define $\widehat{\boldsymbol{\xi}}_f$ as the vector of posterior draws across the $J$ DMUs under Monte Carlo scenario $f$, and set $\Xi=[0,1]^J$. Let $\mathcal{M}(\Xi)$ denote the set of all Borel probability measures supported on $\Xi$. The order-one Wasserstein distance between
distributions $P$ and $Q$ in $\mathcal{M}(\Xi)$ is
\begin{equation*}
  W_1(P,Q)
  = \inf_{\Pi\in\mathcal{C}(P,Q)}
    \int_{\Xi\times\Xi}\|\boldsymbol{\xi}-\boldsymbol{\xi}'\|_1\,\mathrm{d}\Pi(\boldsymbol{\xi},\boldsymbol{\xi}'),
\end{equation*}
where $\mathcal{C}(P,Q)$ is the set of all joint distributions with marginals $P$ and $Q$.

\begin{definition} \label{definition1}
Given the empirical distribution
$\hat{P}_F = \frac{1}{F}\sum_{f=1}^F\delta_{\widehat{\boldsymbol{\xi}}_f}$ over the $F$ Monte Carlo scenarios and a radius $\varepsilon\geq0$, the Wasserstein ambiguity ball of order one is
\begin{equation*}
  B_\varepsilon(\hat{P}_F)
  = \Bigl\{Q\in\mathcal{M}(\Xi)\;\Big|\;W_1(Q,\hat{P}_F)\le\varepsilon\Bigr\},\qquad \varepsilon \geq0
\end{equation*}
\end{definition}

When $\varepsilon=0$, the ambiguity set contains only the empirical distribution 
$\hat{P}_F$, reducing the model to the sample average approximation. However, as $\varepsilon$ increases, the set of plausible distributions expands, causing the model to hedge against distributional uncertainty and provide more conservative performance evaluations~\citep{mohajerin2018data}.

Consider a constraint $l(\boldsymbol{\xi})\le 0$, where $\boldsymbol{\xi}$ denotes a realization of the uncertain parameters. The distributionally robust counterpart to \ref{model:dea} requires the constraint to hold in expectation under the worst-case distribution in the ambiguity set~\citep{kuhn2019wasserstein}:
\begin{equation} \label{eq:dro_ball}
  \sup_{Q\in B_\varepsilon(\hat{P}_F)} \mathbb{E}^Q[l(\boldsymbol{\xi})]\le0.
\end{equation}
We apply this construction to each input and output indicator separately, yielding constraint-specific ambiguity sets rather than a joint distribution over all $K$ indicators.

If $l(\boldsymbol \xi)$ can be written as the pointwise maximum of finitely many affine pieces, the infinite-dimensional problem described by  \eqref{eq:dro_ball} can be reformulated as a finite-dimensional convex optimization problem~\citep{mohajerin2018data}. We use this result to derive a distributionally robust counterpart of \ref{model:dea} under a 1-Wasserstein ambiguity set. Specifically, we reformulate the input and output indicator constraints, i.e., \eqref{constraint:input}--\eqref{constraint:output}, and then identify several structural properties of the resulting formulation.

\begin{proposition} \label{prop:dro_input_output}
Suppose that the support of each uncertain input and output vector is
$\Xi=[0,1]^J$. The distributionally robust counterpart of input
constraints \eqref{constraint:input} is
\begin{align}
  \label{eq:in_dro_obj}
  &\gamma_i\varepsilon^{\mathrm{in}}
  +\frac{1}{F}\sum_{f=1}^F s_{if}\le0,
  &&\forall\,i,\\
  \label{eq:in_scenario}
  &\left(\sum_{j=1}^J\lambda_j\hat{x}_{ijf}
  -\hat{x}_{iof}\right)
  -\sum_{j=1}^J\nu_{ijf}\hat{x}_{ijf}
  +\sum_{j=1}^J\nu_{ijf}^{+}
  \le s_{if},
  &&\forall\,i,f,\\
\label{eq:in_peer}
&-\gamma_i\le\nu_{ijf}-\lambda_j\le\gamma_i,
&&\forall\,i,\,j\ne o,\,f,\\  
\label{eq:in_dmu}
&-\gamma_i\le\nu_{iof}-\lambda_o+1\le\gamma_i,
&&\forall\,i,f,\\
  \label{eq:in_support}
  &\nu_{ijf}^{+}\ge\nu_{ijf},\quad
  \nu_{ijf}^{+}\ge0,\quad
  \nu_{ijf}\in\mathbb{R},\quad
  \gamma_i\ge0,
  &&\forall\,i,j,f.
\end{align}
Similarly, the distributionally robust counterpart of output
constraints \eqref{constraint:output} is
\begin{align}
  \label{eq:out_dro_obj}
  &\beta_r\varepsilon^{\mathrm{out}}
  +\frac{1}{F}\sum_{f=1}^F t_{rf}\le0,
  &&\forall\,r,\\
  \label{eq:out_scenario}
  &\left(\varphi\hat{y}_{rof}
  -\sum_{j=1}^J\lambda_j\hat{y}_{rjf}\right)
  -\sum_{j=1}^J\omega_{rjf}\hat{y}_{rjf}
  +\sum_{j=1}^J\omega_{rjf}^{+}
  \le t_{rf},
  &&\forall\,r,f,\\
  \label{eq:out_peer}
&-\beta_r\le\omega_{rjf}+\lambda_j\le\beta_r,
&&\forall\,r,\,j\ne o,\,f,\\
\label{eq:out_dmu}
&-\beta_r\le\omega_{rof}-\varphi+\lambda_o\le\beta_r,
&&\forall\,r,f,\\
  \label{eq:out_support}
  &\omega_{rjf}^{+}\ge\omega_{rjf},\quad
  \omega_{rjf}^{+}\ge0,\quad
  \omega_{rjf}\in\mathbb{R},\quad
  \beta_r\ge0,
  &&\forall\,r,j,f.
\end{align}
\end{proposition}

As a consequence of Proposition~\ref{prop:dro_input_output}, \ref{model:dro_dea} for DMU $o$ now becomes
\begin{equation}
\label{model:dro_dea}\tag{DRO-DEA}
\max_{\varphi,\,\lambda,\,s,\,t,\,\gamma,\,\beta,\,
\nu,\,\omega,\nu^{+},\,\omega^{+}}\;\varphi
\qquad
\textrm{subject to}
\qquad
\eqref{constraint:normalization}-\eqref{constraint:nn},
\qquad
\eqref{eq:in_dro_obj}-\eqref{eq:out_support}.
\end{equation}

When $\varepsilon^{\mathrm{in}}=\varepsilon^{\mathrm{out}}=0$ and $F=1$, Definition~\ref{definition1} gives $B_0(\hat P_1)=\{\hat P_1\}$. Hence, for every constraint function $l(\boldsymbol \xi)$, $\sup_{Q\in B_0(\hat P_1)}
\mathbb{E}^Q[l(\boldsymbol \xi)]=\mathbb{E}^{\hat P_1}[l(\boldsymbol \xi)] =l(\hat{\boldsymbol \xi}_1)$. Therefore, every distributionally robust constraint reduces to its deterministic counterpart evaluated at the single Monte Carlo scenario, i.e., the proposed model \ref{model:dro_dea} coincides exactly with \ref{model:dea}.

\subsection{Structural Properties of \ref{model:dro_dea}}
This section studies the theoretical properties of the proposed distributionally robust DEA model. We first establish that the model remains feasible for any choice of ambiguity radii and characterize how its efficiency scores change as the Wasserstein radii increase. We then analyze continuity with respect to these radii and show that the finite-sample formulation converges to its population counterpart as the number of  BSM posterior draws grows. 

\begin{lemma}\label{lemma:feasible}
For every $\varepsilon^{\mathrm{in}},\varepsilon^{\mathrm{out}}\ge0$,
the following assignment is feasible for \ref{model:dro_dea}:
\begin{align*}
& \lambda_o=1, & &
\lambda_j=0\quad(j\ne o), & & 
\varphi=1, \\
& \nu_{ijf}=\nu_{ijf}^{+}=0, & &  
\omega_{rjf}=\omega_{rjf}^{+}=0,& &
\gamma_i=\beta_r=0,\qquad
s_{if}=t_{rf}=0.
\end{align*}
Thus, for $\boldsymbol \varepsilon = (\varepsilon^{\mathrm{in}}, \varepsilon^{\mathrm{out}})$, the feasible region is nonempty and $\varphi^*(\boldsymbol \varepsilon)\ge1$ for all $\boldsymbol \varepsilon \ge 0$.
\end{lemma}

The result shows that \ref{model:dro_dea} is feasible for any choice of ambiguity radii. Moreover, because the BSM-generated outputs are strictly positive and bounded, the optimal expansion factor is finite. Specifically, for every DMU $o$, a feasible solution with $\varphi=1$ always exists and increasing robustness cannot render the model infeasible. Since $\varphi^*(\boldsymbol{\varepsilon})\ge 1$, the corresponding efficiency score is always bounded above by one. Thus, while increasing the ambiguity radii may affect efficiency scores and the ability to discriminate among DMUs, it does not affect the existence of a feasible efficiency score.

\begin{proposition}  \label{prop:nonincreasing}
The optimal expansion factor $\varphi^*$ is non-increasing in each ambiguity radius, $\varepsilon^{\mathrm{in}}$ and $\varepsilon^{\mathrm{out}}$, holding the other fixed. Equivalently, the corresponding efficiency score $\eta^*=1/\varphi^*$ is non-decreasing as either of the ambiguity radii increases.
\end{proposition}

This finding characterizes the effect of distributional ambiguity on efficiency. Increasing either ambiguity radius enlarges the corresponding Wasserstein ball, requiring feasibility under a broader set of distributions and thereby shrinking the feasible region. As a consequence, the optimal output expansion factor $\varphi^*$ is weakly decreasing, while the corresponding efficiency score is weakly increasing. Importantly, a higher robust efficiency score does not indicate improved DMU performance. Instead, it reflects a more conservative evaluation that results from greater protection against distributional uncertainty. 

\begin{proposition}  \label{prop:asymptotic}
Assume that all input and output indicators satisfy
$\hat{x}_{ijf},\hat{y}_{rjf}\in[0,1]$. Set 
$\varepsilon = \varepsilon^{\mathrm{in}} = \varepsilon^{\mathrm{out}}$. Then, if $\varepsilon\rightarrow\infty$, the optimal efficiency score
$\eta^*(\varepsilon)
=
1/\varphi^*(\varepsilon)
\rightarrow1$. 
\end{proposition}

As the common ambiguity radius $\varepsilon$ increases, the DRO constraints 
derived in Proposition~\ref{prop:dro_input_output} become increasingly restrictive, shrinking the feasible region. However, by Lemma~\ref{lemma:feasible}, the self-benchmark solution with $\varphi=1$ always remains feasible. Thus, as $\varepsilon\to\infty$, any expansion factor exceeding one becomes infeasible, and all DMUs converge to this solution. Thus, excessively large ambiguity radii eliminate the model's ability to rank DMUs.

\begin{proposition}
\label{prop:lipschitz_constant}
Fix the ambiguity radii $\boldsymbol{\varepsilon}_{p_1} = \left(\varepsilon_{p_1}^{\mathrm{in}},\varepsilon_{p_1}^{\mathrm{out}}\right)$ and assume that $y_{\min,o} := \min_{r=1,\ldots,R}\, \bar y_{ro} >0.$
Then, let $\left(
\varphi_{p_1},\boldsymbol{\lambda}^1,
\boldsymbol{\gamma}^1,\boldsymbol{s}^1,\ldots
\right)$ be an optimal solution at
$\boldsymbol{\varepsilon}_{p_1}$, and define
\begin{equation*}
\Omega_o =
\min_{i: \,\gamma_i^1>0}
\frac{
-\left( \gamma_i^1\varepsilon_{p_1}^{in}
+ \frac{1}{F}\sum_{f=1}^F s_{if}^1
\right)}{\gamma_i^1},
\end{equation*}
where $\Omega_o=+\infty$ if $\gamma_i^1=0$ for all $i$. If $\Omega_o>0$, then the optimal expansion factor
$\varphi^*(\boldsymbol{\varepsilon})$ is continuous at
$\boldsymbol{\varepsilon}_{p_1}$. More specifically, the following properties hold:
\begin{enumerate}
\item For every $\Delta^{in}\in[0,\Omega_o]$,
$\varphi^*\left(\varepsilon_{p_1}^{in}+\Delta^{in},\varepsilon_{p_1}^{out}\right)= \varphi^*\left(\varepsilon_{p_1}^{in},\varepsilon_{p_1}^{out}\right).$
\item For every fixed $\varepsilon^{\mathrm{in}}\ge0$ and all
$\varepsilon_{p_1}^{out},\varepsilon_{p_2}^{out}\ge0$,
\begin{equation*}
\left|\varphi^*\left(\varepsilon^{\mathrm{in}},\varepsilon_{p_2}^{out}\right)
- \varphi^*\left(\varepsilon^{\mathrm{in}},\varepsilon_{p_1}^{out}
\right)\right|
\le
\frac{1}{y_{\min,o}^2}
\left|\varepsilon_{p_2}^{out}-\varepsilon_{p_1}^{out}\right|.
\end{equation*}
\item The function $\varepsilon^{\mathrm{in}} \longmapsto
\varphi^*(\varepsilon^{\mathrm{in}},\varepsilon_{p_1}^{out})$
is left-continuous at $\varepsilon_{p_1}^{in}$.
\end{enumerate}
Consequently, the efficiency score
$\eta^*=1/\varphi^*$ is also continuous at
$\boldsymbol{\varepsilon}_{p_1}$.
\end{proposition}

The result establishes the local stability of the robust efficiency score with respect to the ambiguity radii. Over the interval defined by $\Omega_o > 0$, the optimal value is locally invariant to the input ambiguity radius, while its sensitivity to the output ambiguity radius is bounded by a Lipschitz constant. Consequently, small changes in $\varepsilon^{\mathrm{in}}$ and $\varepsilon^{\mathrm{out}}$ do not induce large changes in the efficiency score. The proof separately analyzes the input and output ambiguity sets. While input-side stability follows from the persistence of the optimal solution when $\Omega_o >0$, output-side stability is established by bounding the slope of the upper envelope of the objective by $1/y_{\min,o}^2$. Thus, the robust efficiency score varies continuously whenever the evaluated DMU has strictly positive average outputs and $\Omega_o>0$.

\begin{corollary}\label{cor:population_continuity}
Fix distributions
$\mathcal P=\{P_i\}_{i=1}^I\cup\{P_r\}_{r=1}^R$, and let
$\varphi_{\mathcal P}^*(\boldsymbol{\varepsilon})$ denote the optimal
value of the population counterpart of \ref{model:dro_dea}. Under the
population analogues of the assumptions from
Proposition~\ref{prop:lipschitz_constant}, 
$\varphi_{\mathcal P}^*$ and
$\eta_{\mathcal P}^*=1/\varphi_{\mathcal P}^*$ are continuous at
$\boldsymbol{\varepsilon}$.
\end{corollary}

The corollary extends Proposition~\ref{prop:lipschitz_constant} from finite-sample ambiguity sets to the underlying population distributions. The proof follows the same arguments after replacing the empirical distributions with nominal distributions $P_i$ and $P_r$ and introducing the population analogues of $y_{\min,o}$ and $\Omega_o$. Consequently, the population objective is continuous in the ambiguity radii, allowing us to relate \ref{model:dro_dea} with its population counterpart.

\begin{proposition}\label{prop:consistency_F}
Fix $\boldsymbol{\varepsilon}=(\varepsilon^{\mathrm{in}},\varepsilon^{\mathrm{out}})>0$ and take $F$ i.i.d.\ draws from a fixed $q(\boldsymbol{\theta})$. Assume a positive and finite temperature parameter. Under the conditions of Proposition~\ref{prop:lipschitz_constant} and Corollary~\ref{cor:population_continuity}, the efficiency score of every DMU under \ref{model:dro_dea} converges almost surely, as $F\to\infty$, to its counterpart under the  BSM posterior predictive distributions.
\end{proposition}

The result justifies approximating the posterior distribution with a finite number of Monte Carlo draws. The proof sandwiches the empirical ambiguity sets between population-centered Wasserstein balls. Using Corollary~\ref{cor:population_continuity}, both upper and lower bounds converge to the same limit, establishing consistency of the empirical model and showing that Monte Carlo approximation error vanishes as the number of draws $F\to\infty$.

These results establish that \ref{model:dro_dea} is well-defined, locally continuous in the ambiguity radii, and converges to its population counterpart as the number of Monte Carlo draws increases. Feasibility is guaranteed for all ambiguity radii because each DMU can always benchmark against itself (Lemma~\ref{lemma:feasible}). Increasing the Wasserstein radii yields a more conservative evaluation by shrinking the feasible region (Proposition~\ref{prop:nonincreasing}), although excessively large radii eliminate discrimination altogether by driving all efficiency scores toward one (Proposition~\ref{prop:asymptotic}). The continuity result ensures efficiency scores change continuously with ambiguity radii whenever the slack condition in Proposition~\ref{prop:lipschitz_constant}, i.e., $\Omega_o>0$, holds, while Corollary~\ref{cor:population_continuity} extends this requirement to the corresponding population analogue. This condition excludes cases in which an arbitrarily small increase in the input ambiguity radius makes the selected optimal solution infeasible, and allows for nondegenerate solutions in which the solution remains feasible under sufficiently small perturbations. Finally, the consistency property then shows that the finite-sample model converges almost surely to its population counterpart as the number of BSM-posterior draws increases (Proposition~\ref{prop:consistency_F}). Thus, \ref{model:dro_dea} explicitly accounts for uncertainty propagated from the BSM-generated indicator values into the DEA model for organizational performance evaluation.

Nevertheless, a major computational challenge in solving \ref{model:dro_dea} is that each DMU-specific optimization problem contains $O\bigl(K \times F \times J\bigr)$ dual variables. This arises because $\boldsymbol{\nu}_{if}$ and $\boldsymbol{\omega}_{rf}$ must be defined for every peer ($J$) and posterior draw ($F$). Although $K$ is typically small (e.g., $K=7$ in our case study), the product $F \times J$ can be on the order of hundreds of thousands or even millions, resulting in extremely large optimization problems. We therefore derive an exact reformulation that is computationally more tractable.

\begin{proposition} \label{prop:compact_dro}
Over the region defined by $\varphi\ge1$, \ref{model:dro_dea} has identical feasible projections onto $(\varphi,\boldsymbol{\lambda})$ as the following compact, scenario-free model:
\begin{align}
\label{model:compact_dro}
\max_{\varphi,\,\lambda,\,\gamma,\,\beta,\,
\chi,\,h}\quad 
&\varphi \tag{C-DRO-DEA}\\
\text{s.t.}\quad
\label{eq:compact_input}
&\gamma_i\varepsilon^{\mathrm{in}}
+\sum_{\substack{j=1\\j\ne o}}^J
\lambda_j\bar x_{ij}
-\chi_i\bar x_{io}
\le0,
&&\forall i,\\
\label{eq:compact_input_peer}
&\lambda_j\le\gamma_i,
&&\forall i,\ j\ne o,\\
\label{eq:compact_p_gamma}
&0\le \chi_i\le\gamma_i,
&&\forall i,\\
\label{eq:compact_p_lambda}
&\chi_i\le1-\lambda_o,
&&\forall i,\\
\label{eq:compact_output}
&\beta_r\varepsilon^{\mathrm{out}}
+h_r\bar y_{ro}
-\sum_{\substack{j=1\\j\ne o}}^J
\chi_{rj}\bar y_{rj}
\le0,
&&\forall r,\\
\label{eq:compact_q_lambda}
&0\le\chi_{rj}\le\lambda_j,
&&\forall r,\ j\ne o,\\
\label{eq:compact_q_beta}
&\chi_{rj}\le\beta_r,
&&\forall r,\ j\ne o,\\
\label{eq:compact_h_focal}
&h_r\ge\varphi-\lambda_o,
&&\forall r,\\
\label{eq:compact_h_beta}
&-\beta_r\le h_r\le\beta_r,
&&\forall r,\\
\label{eq:compact_vrs}
&\sum_{j=1}^J\lambda_j=1,\\
\label{eq:compact_nonnegative}
&\lambda_j\ge0,\quad
\varphi\ge0,\quad
\gamma_i\ge0,\quad
\beta_r\ge0.
\end{align}
where $\bar{x}_{ij}$ and $\bar{y}_{rj}$ are defined as $\bar{x}_{ij} = \frac{1}{F}\sum_{f=1}^{F}\hat{x}_{ijf}$ and $\bar{y}_{rj} = \frac{1}{F}\sum_{f=1}^{F}\hat{y}_{rjf}$. Consequently, both models have the same optimal expansion factor and efficiency scores.
\end{proposition}

Under \ref{model:compact_dro}, the size of the optimization model is reduced from $O(KFJ)$ to $O(KJ)$. All dependence on the posterior scenarios enters through the sample means $\bar{x}_{ij}$ and $\bar{y}_{rj}$, so the number of optimization variables and constraints no longer grows with the number of posterior draws $F$. Computing these means still requires processing the posterior samples, but this is a one-time preprocessing step rather than part of each DMU-specific optimization problem. Furthermore, Proposition~\ref{prop:compact_dro} establishes that \ref{model:dro_dea} and \ref{model:compact_dro} have identical feasible projections onto $(\varphi,\boldsymbol{\lambda})$ over $\varphi \geq 1$.
Since both models maximize $\varphi$ and admit the self-benchmark solution with $\varphi=1$, they have the same optimal expansion factor $\varphi^*(\boldsymbol{\varepsilon})$ and efficiency score $\eta^*(\boldsymbol{\varepsilon})=1/\varphi^*(\boldsymbol{\varepsilon})$.
Thus, \ref{model:compact_dro} is an exact optimality-preserving reformulation of \ref{model:dro_dea}. It also follows that the more compact formulation preserves the feasibility, monotonicity, asymptotic behavior, and continuity properties established for \ref{model:dro_dea}. The equivalence also extends to the corresponding population formulations, so the statistical consistency result remains valid.

\section{Case Study and Empirical Analysis}
\label{sec:empirical_analysis}
We apply the proposed framework to cybersecurity incident reports from four U.S. states, describing the dataset, performance indicators, Bayesian scoring model training and selection, and subsequent \ref{model:dro_dea} analysis and managerial implications.

\subsection{Data Collection}
\label{sec:data_collection}
We collected publicly available cybersecurity incident reports filed by affected organizations with state regulatory authorities. These reports describe cybersecurity incidents, mitigation actions, recovery processes, and organizational responses~\citep{ashraf2022there}. The final corpus contains 2,054 reports from Maryland, North Dakota, New Hampshire, and Washington. Each report is treated as a narrative and subsequently as a DMU in the efficiency analysis. Panel A of Table~\ref{tab:data_sources} summarizes the corpus by state and coverage period.

The reports varied substantially in format, length, and detail. We first extracted machine-readable text, applying optical character recognition when pages contained insufficient extractable text. We then cleaned the documents to retain incident-relevant information while removing boilerplate and other irrelevant content. As summarized in Panel B of Table~\ref{tab:data_sources}, the cleaned narratives averaged 1,141.09 words (SD = 620.54; median = 1,038).

\begin{table}[h]
\centering
\footnotesize
\caption{Summary of the Cybersecurity Narrative Corpus}
\label{tab:data_sources}
\begin{tabular}{lccc}
\hline
\multicolumn{4}{l}{\textit{Panel A: Data Sources}}\\
\hline
\textbf{State}
& \textbf{Number of Reports}
& \textbf{Coverage Period}
& \textbf{Share of Corpus (\%)} \\
\hline
Maryland
& 474 & 2024--2025 & 23.1 \\

North Dakota
& 272 & 2019--2022 & 13.2 \\

New Hampshire
& 597 & 2025 & 29.1 \\

Washington
& 711 & 2025
& 34.6 \\
\hline

\textbf{Total}
& \textbf{2,054}
& \textbf{2019-2022; 2024-2025}
& \textbf{100.0} \\
\hline

\multicolumn{4}{l}{
\textit{Panel B: Narrative Statistics}}\\
\hline
\textbf{Characteristic}
& \textbf{Value}
& \textbf{Characteristic}
& \textbf{Value} \\
\hline



Mean Word Count
& 1,141
& Standard Deviation
& 620.5 \\

Minimum/Maximum
& 57/7,901
& Median Word Count
& 1,038 \\

\hline
\end{tabular}
\end{table}

Although their structure varies, the reports describe the characteristics of cybersecurity incidents and organizations’ responses, albeit through non-standardized, context-dependent language. This narrative structure motivates the framework developed in Section~\ref{sec:dl}. Drawing on prior cybersecurity research~\citep{xu2022statistical,zadeh2023cybersecurity,conard2024quantifying}, we capture different dimensions of cybersecurity performance using the seven indicators summarized in Table~\ref{tab:indicator_definitions}. Three input indicators characterize incident severity, technical and organizational complexity, and persistence before detection or containment, while four output indicators capture investigation and remediation, disclosure, support for affected consumers, and longer-term security and governance improvements. The distinction between inputs and outputs clarifies the interpretation of efficiency. More specifically, inputs capture pertinent characteristics of the cybersecurity incident, whereas outputs reflect response and recovery dimensions over which organizations have greater influence. Thus, efficient organizations are not simply those that experienced less severe incidents, but those that achieved strong outcomes relative to the conditions they faced. Since the three input indicators measure incident difficulty rather than resource consumption, achieving similar response outcomes under more difficult conditions is considered at least as efficient. Accordingly, the DEA inputs are given by $\hat{x}_{ijf}=1-z_{j,i}^{(f)}$ for $i=\{1,2,3\}$.


\begin{table}[htbp]
\centering
\footnotesize
\caption{\centering Definition of the Cybersecurity Input and Output Indicators}
\label{tab:indicator_definitions}
\begin{tabular}{cccp{0.52\textwidth}}
\hline
\textbf{Type}
& \textbf{Notation}
& \textbf{Indicator}
& \textbf{Definition} \\
\hline

& $x_1$
& Incident Severity
& The overall severity of harm caused by the incident, combining the number of affected individuals, the number of distinct data categories exposed, and the sensitivity of the most sensitive data type involved
~\citep{conard2024quantifying,saligue2025developing}. \\

Inputs
& $x_2$
& Attack Complexity
& Technical and organizational complexity of the incident, reflecting third-party/vendor involvement, attack sophistication, encryption status, and the number of systems affected
~\citep{zadeh2023cybersecurity,saligue2025developing}. \\

& $x_3$
& Incident Persistence
& Length of time that unauthorized access or exposure persisted before detection or containment
~\citep{avanzi2025evolution,xu2022statistical}. \\

\hline

& $y_1$
& Response Capability
& Strength and breadth of the organization's containment, investigative, and forensic response
~\citep{choi2025framework}. \\

& $y_2$
& Disclosure Quality
& Timeliness and formality of engagement with regulators, law enforcement, and affected individuals
~\citep{conard2024quantifying,choi2025framework,xu2022statistical}. \\

Outputs
& $y_3$
& Consumer Support Quality
& Breadth and duration of credit monitoring, identity-protection, and consumer-support services offered to affected individuals
~\citep{conard2024quantifying}. \\

& $y_4$
& Post-Incident Improvement
& Evidence of concrete post-incident security or governance changes
~\citep{choi2025framework}. \\

\hline
\end{tabular}
\end{table}

\subsection{Pairwise Preference Annotation}
\label{sec:annotation_agreement}
We initially trained the scoring model using manually annotated pairwise comparisons. However, disagreement across annotators reduced inter-annotator consistency and the reliability of the resulting training data. Thus, we employed a synthetic decision-modeling approach using \href{https://typesafe.ai/blog/introducing-system-one-models-and-jev}{Jev}-1.13.0 \citep{almeida2026jev} to generate pairwise judgments as well as confidence scores. That is, for each pair of narratives, prompts for each input and output in Table~\ref{tab:indicator_definitions} were independently evaluated for each narrative pair. Comparisons focused on incident evidence rather than writing style or document length.

\begin{table}[b]
\centering
\footnotesize
\caption{Summary of Synthetic Pairwise Annotations Using Jev \citep{almeida2026jev}.}
\label{tab:jev_annotation_summary}
\begin{tabular}{lc}
\hline
\textbf{Characteristic} & \textbf{Value} \\
\hline

Narratives included & 2,054 \\
Comparisons per narrative & 20 \\
Unique narrative pairs & 20,540 \\
Total indicator-level judgments & 143,780 \\
Retained indicator-level judgments & 51,535 (35.84\%) \\
\hline
\end{tabular}
\end{table}

To ensure broad coverage, we randomly ordered the narratives and paired each report with 20 others, yielding 20,540 unique unordered pairs and 143,780 indicator-level judgments. Within each pair, the presentation order was randomized to reduce position bias. Thus, for indicator $k$ and document pair $(a,b)$, the confidence score produced by the decision model is $c_{ab}^{(k)} := 2\max\left\{
p_{ab}^{(k)},1-p_{ab}^{(k)} \right\}-1,$ where $p_{ab}^{(k)}$ is the probability that narrative $a$ is preferred on indicator $k$. For the primary analysis, we retained judgments with $c_{ab}^{(k)}\geq0.90$, meaning that the preferred report was assigned a probability of at least $0.95$. The threshold was applied separately to each indicator. As shown in Table~\ref{tab:jev_annotation_summary}, $51,535$ judgments ($35.84\%$) met this threshold and formed the primary preference dataset used for training.

\subsection{BSM Training and Generated Indicators}
\label{sec:results_bnn}
The Bayesian scoring models use 768-dimensional, indicator-specific narrative embeddings. We trained five candidate models: Bayesian linear Bradley--Terry (BT), Bayesian neural network (BNN), Bayesian Gaussian process (BGP), Bayesian random forest (BRF), and Bayesian support vector machine (BSVM). The BNN uses seven indicator-specific output heads with hidden dimension $H\in\{8,32,64\}$, while linear BT uses indicator-specific linear scoring functions. Independent zero-centered Gaussian priors are used, with hyperparameters selected by five-fold cross-validation using a narrative-level holdout set.

\begin{figure}[t]
\centering
\includegraphics[width=0.95\linewidth] {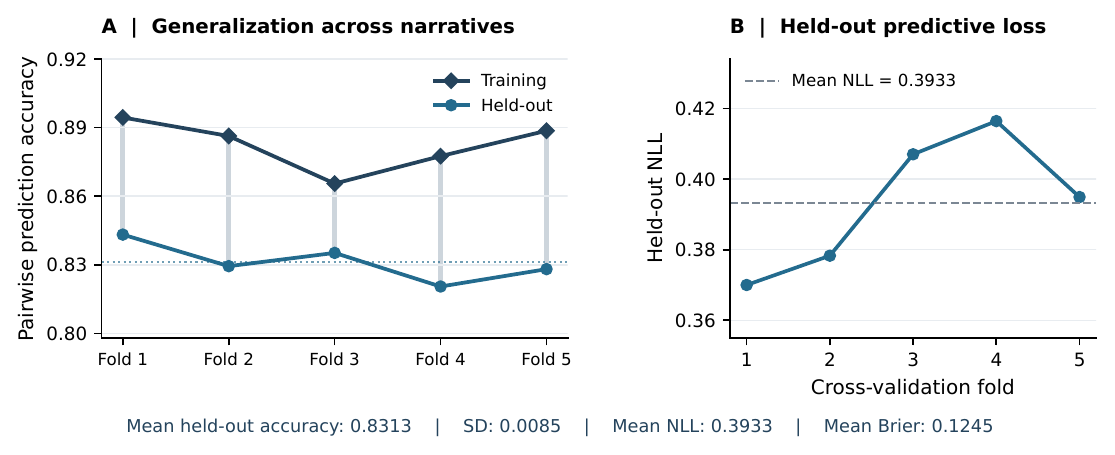}
\caption{Predictive
performance of the Bayesian linear BT model using five-fold cross-validation}
\label{fig:bnn_cv_performance}
\end{figure}

\begin{table}[b]
\centering
\scriptsize
\caption{Bayesian Linear BT Holdout Performance
and Generated Indicator Summary. $\mathrm{Mean}(\bar z)$ and $\mathrm{SD}(\bar z)$ describe the average and between-report variation in posterior-mean scores. $\mathrm{Mean}(\hat{\sigma})$ measures the average posterior uncertainty associated with an individual score. Accuracy is the proportion of correctly classified comparisons; Balanced Accuracy is the arithmetic mean of sensitivity and specificity.}
\label{tab:bnn_summary}
\setlength{\tabcolsep}{3.5pt}
\begin{tabular}{lcccccc}
\hline
\textbf{Indicator}
& \textbf{Accuracy}
& \textbf{Balanced Accuracy}
& \textbf{$N_{\mathrm{test}}$}
& $\boldsymbol{\mathrm{Mean}(\bar z)}$
& $\boldsymbol{\mathrm{SD}(\bar z)}$
& $\boldsymbol{\mathrm{Mean}(\hat{\sigma})}$ \\
\hline
$x_1$: Incident severity
& 0.8495 & 0.8530 & 1,143
& 0.5024 & 0.2048 & 0.0631 \\
$x_2$: Attack complexity
& 0.8881 & 0.8904 & 1,215
& 0.4955 & 0.2052 & 0.0569 \\
$x_3$: Incident persistence
& 0.7210 & 0.7181 & 1,670
& 0.4966 & 0.1974 & 0.1012 \\
$y_1$: Response capability
& 0.8108 & 0.8148 & 1,697
& 0.4979 & 0.2019 & 0.0728 \\
$y_2$: Disclosure quality
& 0.8597 & 0.8519 & 392
& 0.4987 & 0.2025 & 0.0819 \\
$y_3$: Consumer support quality
& 0.9056 & 0.9056 & 2,479
& 0.4998 & 0.2073 & 0.0413 \\
$y_4$: Post-incident improvement
& 0.7946 & 0.7957 & 1,719
& 0.4993 & 0.2008 & 0.0822 \\
\hline
\end{tabular}
\end{table}

The Bayesian linear BT model achieved the strongest predictive performance among the candidate models, with mean held-out accuracy of $0.8313$, negative log-likelihood (NLL) of $0.3933$, and Brier score of $0.1245$. We also evaluated six model refinements; since none improved held-out accuracy, we retained the original linear specification. Figure~\ref{fig:bnn_cv_performance} summarizes its performance, with mean training and held-out accuracies of $0.8825$ and $0.8313$, respectively, corresponding to a generalization gap of $0.0512$.

Following model selection, we generated $F=300$ posterior draws from the Bayesian linear BT model and applied the centering and temperature-scaling transformation described in Section~\ref{sec:bnn_ltr}. This produced three input and four output indicator scores, together with their posterior uncertainty, for all $2{,}054$ cybersecurity reports. Table~\ref{tab:bnn_summary} reports predictive performance and the characteristics of the generated scores by indicator. Held-out accuracy ranges from $0.7210$ for incident persistence ($x_3$) to $0.9056$ for consumer support quality ($y_3$), with corresponding balanced accuracies ranging from $0.7181$ to $0.9056$. The table also summarizes the report-level posterior quantities defined in Section~\ref{sec:bnn_ltr}.  Between-report standard deviations range from $0.1974$ to $0.2073$, while average posterior standard deviations range from $0.0413$ to $0.1012$. Thus, the model provides meaningful out-of-sample discrimination and differentiation across reports, while retaining sufficient posterior uncertainty to motivate its explicit treatment in the subsequent performance analysis.

\begin{figure}[t]
\centering
\includegraphics[width=0.9\linewidth]
{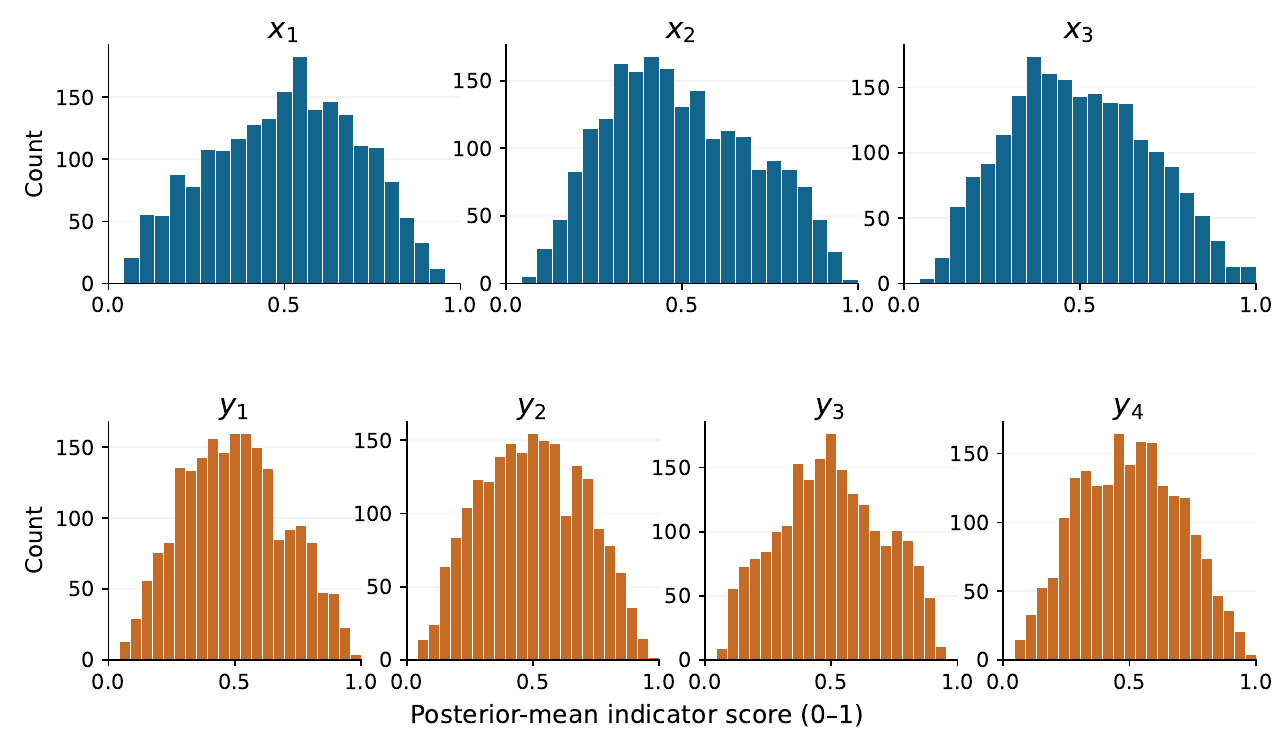}
\caption{Posterior distributions of the seven
generated indicators across $2{,}054$ reports.}
\label{fig:score_dist}
\end{figure}

Finally, Figure~\ref{fig:score_dist} shows that the generated scores span broad portions of the unit interval rather than concentrating around a few common values (mode collapse) or at the boundaries. Although their means are near $0.5$, the observed between-report variation indicates meaningful differentiation across reports, while the posterior standard deviations capture remaining uncertainty. Accordingly, we use the posterior means as inputs to deterministic DEA and the posterior draws to incorporate scoring uncertainty in \ref{model:dro_dea}.

\subsection{Sensitivity Analysis of Pipeline Output}
\label{sec:pipeline_output}
We first evaluate all $2,054$ cybersecurity reports using \ref{model:dea} and the compact reformulation \ref{model:compact_dro}. The deterministic model evaluates efficiency using mean indicator values from the posterior, whereas \ref{model:dro_dea} accounts for distributional ambiguity. Because both models use the same fitted posterior, their comparison isolates the effect of the ambiguity adjustment on efficiency scores and rankings. The baseline analysis uses $F=300$ posterior draws, a confidence threshold of $C=0.90$, and Wasserstein radii $\varepsilon^{\mathrm{in}}=\varepsilon^{\mathrm{out}}=0.02$. The sensitivity of the efficiency scores, rankings, and frontier classifications to alternative choices of these parameters is examined in the subsequent analyses. Table~\ref{tab:pipeline_output} summarizes the efficiency scores of \ref{model:compact_dro} as compared to its deterministic benchmark.

\begin{table}[b]
\centering
\footnotesize
\caption{\centering Deterministic and Distributionally Robust DEA
($\varepsilon^{\mathrm{in}}=\varepsilon^{\mathrm{out}}=0.02$, $F=300$, $C=0.90$)}
\label{tab:pipeline_output}

\begin{tabular*}{0.92\textwidth}
{@{\extracolsep{\fill}}lrr@{}}
\hline
\multicolumn{3}{l}{\textit{Panel A: Efficiency-score distributions}}\\
\hline
\textbf{Statistic}
& \textbf{DET-DEA}
& \textbf{DRO-DEA} \\
\hline

Mean Score & 0.7640 & 0.7956 \\
Standard deviation & 0.1685 & 0.1658 \\
Minimum Score & 0.1188 & 0.1405 \\
Median Score & 0.7864 & 0.8183 \\
Efficient DMUs & 140 (6.82\%) & 253 (12.32\%) \\
\hline
\multicolumn{3}{l}{\textit{Panel B: Comparison of DRO-DEA and DET-DEA}}\\
\hline
\textbf{Metric}
& \multicolumn{2}{c}{\textbf{Value}} \\
\hline

Median DMU-Level Increase & \multicolumn{2}{c}{0.0260} \\

DMUs with Efficiency Change
& \multicolumn{2}{c}{1,914 (93.18\%)} \\

Kendall's Rank Correlation Coefficient ($\tau$)
& \multicolumn{2}{c}{0.9361} \\

Jaccard Similarity of the Frontier
& \multicolumn{2}{c}{0.5534} \\

Mean Absolute Rank Change
& \multicolumn{2}{c}{53.54} \\
\hline
\end{tabular*}

\begin{minipage}{0.92\textwidth}
\footnotesize
\textit{Note.} DMU-level changes are calculated as
$\eta^*_{\mathrm{DRO}}-\eta^*_{\mathrm{DET}}$, positive values indicate higher DRO scores.
\end{minipage}
\end{table}
Accounting for measurement ambiguity changes both efficiency scores and performance classifications. Mean efficiency increases from $0.7640$ under \ref{model:dea} to $0.7956$ with \ref{model:dro_dea}, reflecting the different efficiency frontier obtained when uncertainty in the generated indicators is incorporated. More importantly, accounting for uncertainty changes the resulting performance comparisons. Specifically, although the overall rankings remain highly correlated (Kendall's $\tau=0.9361$), DMUs move an average of $53.54$ positions, and membership on the efficient frontier changes substantially. In particular, the number of efficient DMUs increases from $140$ to $253$, with a frontier Jaccard similarity of only $0.5534$. Thus, while accounting for uncertainty largely preserves the overall ordering, it can materially change individual rankings and which DMUs are considered to be exemplars.
\begin{figure}[t]
\centering
\includegraphics[width=0.95\textwidth]{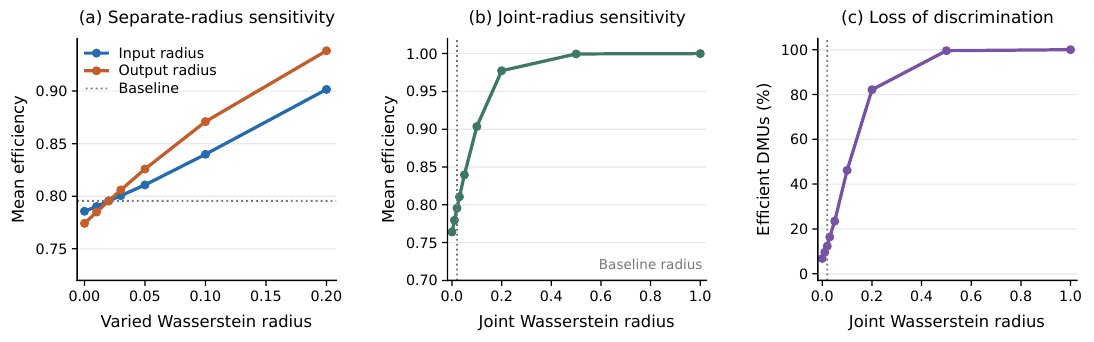}
\caption{\centering Sensitivity of mean efficiency to the input, output, and joint ambiguity radii.}
\label{fig:eps_sensitivity}
\end{figure}

We next examine the sensitivity of the results to the choice of Wasserstein radii. In Figure~\ref{fig:eps_sensitivity}, we vary the input and output radii separately and jointly; when varied separately, the other radius is fixed at $0.02$. Consistent with Proposition~\ref{prop:nonincreasing}, mean efficiency increases monotonically with either radius, with no violations across the experiments (tolerance $10^{-6}$). Output-side ambiguity has a 
stronger effect on mean efficiency. In particular, with a radius of $0.20$, mean efficiency reaches $0.9383$ when only the output radius increases, as compared with $0.9016$ when only the input radius increases. In contrast, input-side ambiguity produces larger changes in rankings. This suggests that input-side 
ambiguity affects relative performance more unevenly across DMUs, leading to larger ranking changes, whereas output-side ambiguity has a broader effect on the value of overall efficiency scores.

Increasing the joint radius reveals a broader protection--discrimination trade-off. Mean efficiency rises from 
$0.7640$ at zero ambiguity to $0.9773$ at $\varepsilon=0.20$, where 82.1\% of DMUs are efficient. At $\varepsilon=0.50$, this share reaches 99.6\%, and at $\varepsilon=1.00$, all DMUs are efficient, consistent with 
Proposition~\ref{prop:asymptotic}. Ranking stability also declines as ambiguity increases: relative to the baseline, Kendall's $\tau$ remains high at nearby radii ($0.9640$ at $\varepsilon=0.01$ and $0.9668$ at $\varepsilon=0.03$) but falls to $0.4662$ at $\varepsilon=0.20$. Thus, greater ambiguity provides more protection against measurement uncertainty 
but eventually reduces the model's ability to distinguish performance across DMUs. Consequently, a radius of $0.02$ 
provides a moderate adjustment while preserving substantial variation in efficiency scores and rankings.

\begin{table}[t]
\centering
\footnotesize
\caption{\centering Monte Carlo Stability of the DRO-DEA model. Mean denotes the average DEA score, Efficient denotes the number of DMUs on the efficient frontier, MAE denotes the mean absolute error, and Efficient-Set Similarity measures the overlap in efficient DMUs relative to the benchmark case of $F=300$, $C=0.9$.}
\label{tab:mc_stability}
\begin{tabular}{rrrrrr}
\hline
$\boldsymbol{F}$
& \textbf{Mean}
& \textbf{Efficient}
& \textbf{MAE}
& \textbf{Kendall's $\boldsymbol{\tau}$}
& \textbf{Efficient-set Similarity} \\
\hline
25  & 0.7962 & 252 & 0.0097
    & 0.9407 & 0.9057 \\
50  & 0.7954 & 255 & 0.0068
    & 0.9553 & 0.9316 \\
100 & 0.7961 & 257 & 0.0044
    & 0.9685 & 0.9615 \\
200 & 0.7953 & 250 & 0.0019
    & 0.9822 & 0.9803 \\
300 & 0.7956 & 253 & 0.0000
    & 1.0000 & 1.0000 \\
\hline
\end{tabular}

\begin{minipage}{0.92\textwidth}
\footnotesize
\end{minipage}
\end{table}

\begin{table}[b]
\centering
\footnotesize
\caption{\centering Sensitivity of DRO-DEA results to the annotation-confidence threshold. Mean denotes the average DEA score, Efficient denotes the number of DMUs on the efficient frontier, MAE denotes the mean absolute error, and Efficient-Set Similarity measures the overlap in efficient DMUs relative to the benchmark case $C=0.9$.}
\label{tab:confidence_stability}
\begin{tabular}{cccccc}
\hline
$\boldsymbol{C}$
& \textbf{Mean}
& \textbf{Efficient}
& \textbf{MAE}
& \textbf{Kendall's $\boldsymbol{\tau}$}
& \textbf{Efficient-Set Similarity} \\
\hline
0.00 & 0.7887 & 250
     & 0.0469 & 0.7467
     & 0.5242 \\
0.25 & 0.7946 & 244
     & 0.0466 & 0.7477
     & 0.5340 \\
0.50 & 0.7966 & 244
     & 0.0429 & 0.7691
     & 0.5678 \\
0.75 & 0.7972 & 244
     & 0.0360 & 0.8028
     & 0.6032 \\
0.90 & 0.7956 & 253 & - & - & - \\
1.00 & 0.7901 & 252
     & 0.0699 & 0.6220
     & 0.4306 \\
\hline
\end{tabular}

\begin{minipage}{0.92\textwidth}
\footnotesize
\end{minipage}
\end{table}

We now assess whether the number of posterior draws affects the results. In this regard, Table~\ref{tab:mc_stability} 
shows substantial stability of efficiency scores, rankings, and frontier membership as $F$ approaches $300$. At $F=200$, 
the mean absolute efficiency difference is $0.0019$, Kendall's $\tau=0.9822$, and efficient-set similarity is $0.9803$. The results are consistent with Proposition~\ref{prop:consistency_F} and indicate that sampling contributes relatively little variation.

In contrast, the annotation-confidence threshold has a more substantive effect on performance evaluation. As demonstrated 
in Table~\ref{tab:confidence_stability}, mean efficiency remains relatively stable across thresholds 
($0.7887$--$0.7972$), but rankings and frontier membership change considerably. For instance, relative to 
the baseline confidence level of $C=0.90$, Kendall's $\tau$ ranges from $0.6220$ to $0.8028$, efficient-set similarity from $0.4306$ to $0.6032$, and the number of efficient DMUs from $244$ to $252$. The particularly low agreement at $C=1.00$ suggests that imposing an overly restrictive threshold can also be problematic by substantially reducing the available data for training. Consequently, the results point to a trade-off between judgment confidence and training-data coverage. More specifically, a sufficiently high confidence threshold can reduce the influence of uncertain judgments, which is consistent with prior evidence that annotator disagreement can materially affect classifier performance and downstream model quality 
\citep[e.g.,][]{leonardelli-etal-2021-agreeing,nahum-etal-2025-llms}. However, an overly strict threshold can reduce the information available for estimating latent scores.

Finally, we examine whether the $253$ reports classified as efficient
under \ref{model:dro_dea} are proportionally distributed across states. Given an overall efficiency rate of 12.32\%, the expected counts based on each state's share of the corpus are approximately $58$ for Maryland, $34$ for North Dakota, $74$ for New Hampshire, and $88$ for Washington, as compared with observed counts of $50$, $30$, $75$, and $98$, respectively. The ratios of observed to expected counts are $0.86$, $0.90$, $1.02$, and $1.12$, respectively, indicating modest variation in frontier representation across states, which may reflect general differences in cybersecurity performance, state-level reporting requirements, or even incident report composition.

\subsection{Implications for Cybersecurity}
\label{sec:managerial_insights}
\begin{figure}[b]
\centering
\includegraphics[width=0.78\linewidth]
{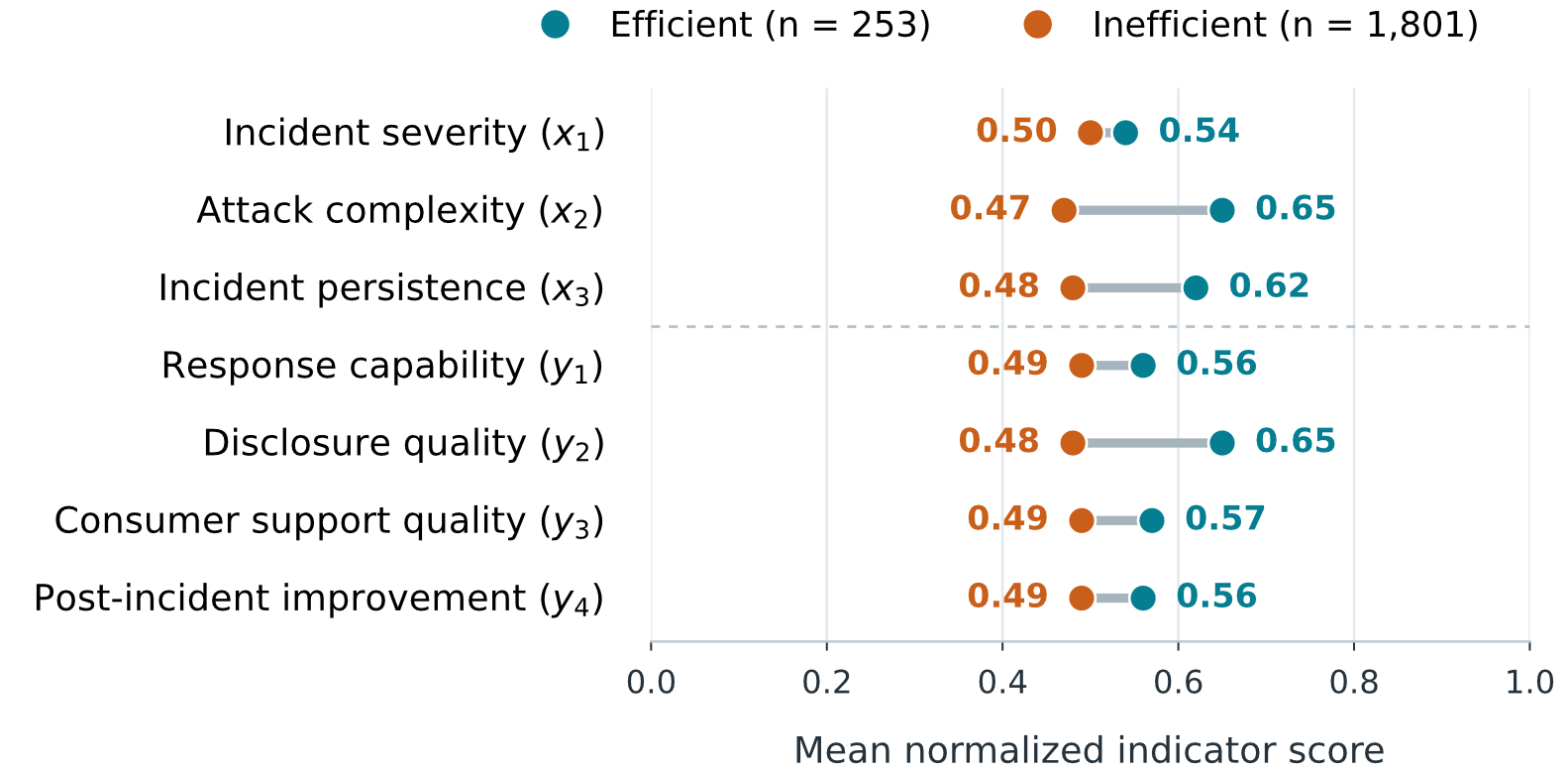}
\caption{Mean normalized indicator scores for efficient and inefficient DMUs under \ref{model:compact_dro}. Points denote group means, and horizontal segments show the difference between efficient and inefficient DMUs.}
\label{fig:managerial_profiles}
\end{figure}

Our findings offer three important implications for cybersecurity
leaders, insurers, and regulators. First, performance must be assessed not only in terms of the nature of an incident but also the effectiveness of the organization's response. Figure~\ref{fig:managerial_profiles} shows that efficient reports are associated with higher attack complexity and incident persistence, yet exhibit stronger disclosure quality and consumer support. This finding reinforces cybersecurity frameworks that emphasize prevention, detection, response, and communication~\citep{pascoe2024nist,nelson2025incident}.
Consequently, organizational preparedness and disclosure transparency should therefore be central to cybersecurity performance assessments.

Second, the results demonstrate the importance of accounting for uncertainty when using unstructured data for performance benchmarking. For instance, we find that annotation consistency plays an extremely important role in the stability of indicator scores and rankings (Section~\ref{sec:annotation_agreement}), while the deterministic DEA model identifies 140 efficient reports, as compared with 253 under \ref{model:compact_dro} (Section~\ref{sec:pipeline_output}). These findings indicate that uncertainty in the scoring and interpretation of unstructured textual data can materially affect which organizations appear to constitute the performance frontier in such pipelines. Moreover, agreement across performance evaluation models does not necessarily imply that the resulting rankings are reliable. Accordingly, DMUs whose benchmark status is highly sensitive to uncertainty or annotation quality should receive additional scrutiny, particularly in high-stakes applications where expert annotation or verification may be warranted.

Finally, the relatively high posterior uncertainty and lower predictive accuracy associated with incident persistence and post-incident improvement highlight a broader limitation of current disclosure requirements. That is, cybersecurity narratives vary substantially in structure, terminology, and level of detail, making aspects of detection, containment, recovery, remediation, and corrective action difficult to consistently assess and disambiguate across organizations and states. This lack of standardization can hinder performance evaluation. More systematic reporting that preserves sufficient incident-specific details would improve comparability and support more reliable benchmarking~\citep{nelson2025incident}.

\section{Conclusion}
\label{sec:conclusion}
This paper develops a framework for performance evaluation when the relevant operational information is contained primarily in unstructured textual data. The proposed pipeline combines narrative embeddings, pairwise preference learning, Bayesian uncertainty quantification, and distributionally robust DEA to transform textual descriptions into multidimensional performance indicators while explicitly accounting for uncertainty in their measurement. An exact compact reformulation of the resulting Wasserstein DRO-DEA model scales the framework to a benchmarking application with thousands of incidents.

The empirical analysis of $2,054$ cybersecurity-incident reports demonstrates the potential of narrative-based performance evaluation while also highlighting the importance of measurement uncertainty. The learned indicators capture distinct dimensions of incident characteristics and organizational responses that are difficult to represent using conventional structured measures. The results show that unstructured operational data can support benchmarking when the underlying constructs are latent and context-dependent, as the framework learns performance-relevant differences in meaning from pairwise judgments and propagates the resulting uncertainty through to the efficiency analysis. This is particularly relevant in cybersecurity, where incident disclosures vary substantially in structure, terminology, and detail, underscoring the value of sufficiently detailed reporting.

Two limitations motivate future work. The current application relies on AI-generated pairwise judgments rather than independently validated expert annotations, and reported narratives may incompletely reflect underlying organizational practices. Future work should examine expert-annotated data and alternative approaches for propagating predictive uncertainty. Nevertheless, the framework extends performance measurement to settings where operational information is embedded in narrative data and difficult to quantify.
%
%
%

\bibliographystyle{informs2014}
\bibliography{References}

 


\end{document}